\documentclass[11pt]{article}
\usepackage[preprint]{acl}
\usepackage[T1]{fontenc}
\usepackage{times}
\usepackage{amsmath,amssymb,amsthm,graphicx,booktabs,xcolor,microtype}
\definecolor{link}{HTML}{2968DB}
\hypersetup{colorlinks=true,allcolors=link,pdftitle={Learning Distance for Short and Long Contexts: Shared Token Coordinates and Query-Key Caps},pdfauthor={Haokun Zhou}}
\newtheorem{proposition}{Proposition}
\newcommand{\dq}{Distance-QK}
\newcommand{\sech}{\operatorname{sech}}
\newcommand{\fig}[1]{\includegraphics[width=\linewidth]{figures/#1.pdf}}
\title{Learning Distance for Short and Long Contexts:\\Shared Token Coordinates and Query--Key Caps}
\author{Haokun Zhou}
\begin{document}
\maketitle
\raggedbottom
\begin{abstract}
Transformers must balance a preference for nearby tokens with the ability to retrieve relevant information over long contexts. Conventional positional encodings often measure distance by token counts, while unbounded distance penalties can eventually overwhelm even strong content matches. We introduce Distance and Distance-QK, two positional encodings that learn both how far apart tokens are and how much their separation should matter. Distance constructs continuous, content-dependent coordinates shared across layers and bounds the positional penalty to preserve long-range accessibility. Distance-QK further adapts this bound to each query-key pair, enabling selective long-range retrieval while preserving local sensitivity. Among ten positional encoding methods evaluated on Python, Distance achieves the lowest perplexity at 4K and Distance-QK at 16K and 32K. Across Python and English, Distance-QK consistently outperforms matched RoPE and NoPE baselines in all 18 comparisons. Its perplexity continues to improve as context extends beyond the training window, achieving reductions of up to 8.99\% over RoPE and 5.07\% over NoPE at twice the maximum training length.
\end{abstract}

\section{Introduction}

A function name can occupy one token or eight. In a decoder that measures distance by counting tokens, replacing a short identifier with a more fragmented one pushes every earlier declaration farther from a later call. The code between the declaration and the call has grown in token count. How much farther away should the declaration appear to attention?

This question separates two decisions in positional encoding. The first is \emph{how to measure separation}. Rotary embeddings \citep[RoPE,][]{rope} rotate vectors according to integer positions. ALiBi \citep{alibi} and log-KERPLE \citep{kerple} assign different costs to the same physical offsets. Content-dependent counts \citep{cope} and forget gates \citep{fox} allow the intervening text to affect the score. The second decision is \emph{what that separation should cost}. A linear cost or a sum of forget penalties can eventually overwhelm any fixed preference for a distant match. A common upper bound prevents this outcome but assigns the same limiting cost to all sufficiently distant keys.

\begin{figure*}[t]
\centering
\fig{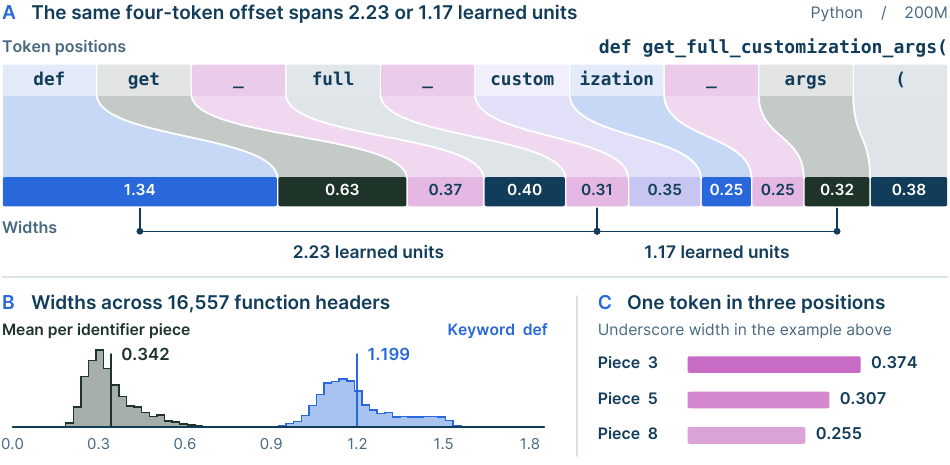}
\caption{\textbf{Equal token counts can span different learned distances.} \textbf{A} A function header from a held-out 32K input. Each band traces one tokenizer piece from its physical width to its measured width. The rows use separate scales. We average the eight coordinate channels of the 200M \dq{} model for display. \textbf{B} Equal-bin counts for 16,557 lexically matched headers from 159 files. Each name contributes one mean across its pieces. Vertical lines mark means. \textbf{C} The same underscore token receives three different widths as its prefix changes.}
\label{fig:coordinates}
\end{figure*}

\paragraph{Learning the coordinate.}
In \textbf{Distance}, a causal encoder assigns each token a vector of positive widths (Figure~\ref{fig:coordinates}). Their cumulative sums define a small set of ordered coordinate axes shared by the global attention layers. A head measures separation between token midpoints on its axis and applies a smooth bounded penalty. This construction lets a run of identifier fragments occupy less space than an equally long run of keywords, without changing the sequence seen by the decoder. We measure this effect in held-out code and compare against the same penalty trained on physical positions.

\paragraph{Learning the price of distance.}
We extend this construction to \textbf{\dq{}}. Each query and key contributes a scalar that adjusts the maximum distance penalty. The adjustment preserves the local slope in learned units yet allows a query to change the relative preference between two remote keys. We derive the crossover condition and test the learned factors in frozen models.

\begin{figure*}[t]
\centering
\fig{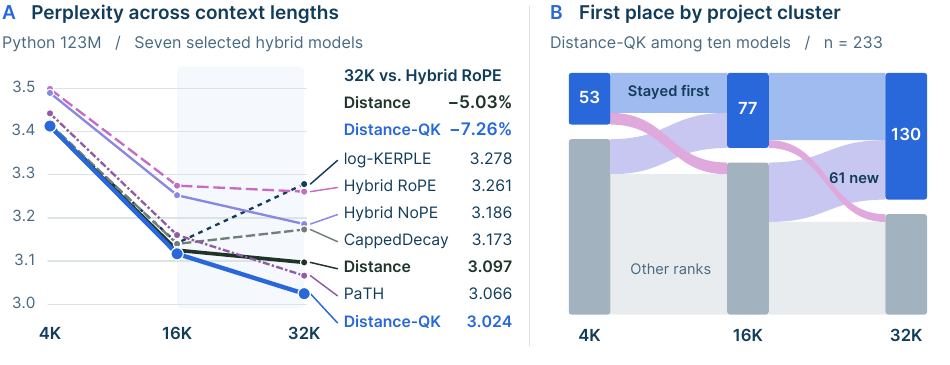}
\caption{\textbf{Distance and Distance-QK lead at different lengths.} \textbf{A} Seven selected hybrid 123M models score identical suffixes. Each has 30 global heads and 114 windowed RoPE heads. Distance has the lowest mean PPL at 4K and \dq{} at 16K and 32K. Shading marks extrapolation. \textbf{B} Blue bars count clusters where \dq{} has the lowest loss among all ten hybrid methods. Ribbon thickness encodes counts. Purple ribbons enter first place and pink ribbons leave it. From 16K to 32K, 61 clusters enter and eight leave.}
\label{fig:frontier}
\end{figure*}

\paragraph{Evidence.}
We match attention windows, training targets and data order. Distance has the lowest 4K perplexity among ten hybrid models on 123M Python. At 32K, learning the coordinate lowers perplexity from 3.1731 to 3.0969, and conditioning the penalty lowers it again to 3.0243. \dq{} leads PaTH, its closest 32K competitor, by 1.36\% and ranks first on 130 of 233 project clusters (Figure~\ref{fig:frontier}). The two steps also improve 32K prediction on English. With all 144 heads global, \dq{} also outperforms RoPE and Distance at each length on 123M Python (Table~\ref{tab:main}).
\section{How positional rules rank old evidence}
\label{sec:prior}

In a Transformer \citep{transformer}, consider a query at $i$ and keys $j<k\le i$. Let $u_{ij}=q_i^\top k_j/\sqrt{d}$ and write an additive positional rule as $s_{ij}=u_{ij}-F_{ij}$. The causal softmax gives
\begin{equation}
 \log\frac{\alpha_{ij}}{\alpha_{ik}}
 = u_{ij}-u_{ik} - (F_{ij}-F_{ik}) .
 \label{eq:margin}
\end{equation}
Two quantities matter. The absolute cost $F_{ij}$ determines how a distant key competes with a new one at zero cost. The difference $F_{ij}-F_{ik}$ determines how two historical keys compete with each other. Table~\ref{tab:rules} separates these questions.

\begin{table*}[t]
\centering
\small
\setlength{\tabcolsep}{3.4pt}
\begin{tabular*}{\textwidth}{@{\extracolsep{\fill}}llll@{}}
\toprule
Rule & Source of position & Cost at large distance & Gap between two receding keys\\
\midrule
RoPE & Relative rotation & Content dependent & Depends on phase and content\\
NoPE & Causal mask only & Zero explicit cost & Zero\\
ALiBi & Physical distance & Linear growth & Fixed by separation\\
FoX & Intervening forget gates & No fixed bound & Fixed by gates between keys\\
CoPE & Query-specific count & Learned position score & Query and count dependent\\
PaTH & Ordered matrix product & Content dependent & Depends on path and content\\
log-KERPLE & Physical distance & Logarithmic growth & Tends to zero\\
CappedDecay & Physical distance & Head ceiling & Tends to zero\\
\midrule
\textbf{Distance} & Learned coordinates & Head ceiling & Tends to zero\\
\textbf{\dq{}} & Learned coordinates & Pair ceiling & Approaches $\gamma r_i(p_j-p_k)$\\
\bottomrule
\end{tabular*}
\caption{Explicit positional effects in a global head. The last column holds the key separation fixed while increasing the age of both keys. The last two rows assume both learned distances grow, with endpoint factors held fixed in the limit. RoPE and PaTH modify the bilinear score directly. Table~\ref{tab:main} compares all ten rules in the same hybrid layout.}
\label{tab:rules}
\end{table*}

\paragraph{Position in the dot product.}
RoPE rotates queries and keys so that their dot product depends on relative phase \citep{rope}. PaTH \citep{path} composes token-dependent Householder-like transformations along the path between query and key. The order of these transformations matters. Both rules can raise or lower the dot product. Neither specifies a monotone distance penalty. NoPE leaves the score unchanged. The causal mask and preceding layers can still convey order \citep{nope,wu}. Hybrid decoders can apply these rules to distinct sets of heads \citep{rnope}.

\paragraph{A persistent preference.}
For a fixed distance function, set $x=i-k$ and $d'=k-j$. As both keys recede, their cost gap is
\begin{equation}
 H_F(x,d')=F(x+d')-F(x).
\end{equation}
For ALiBi \citep{alibi}, $F(x)=mx$ gives $H_F=md'$ at every age. The Forgetting Transformer (FoX) \citep{fox} learns token-dependent gates $f_t$. Its cost $F_{ij}=-\sum_{t=j+1}^{i}\log f_t$ gives
\begin{equation}
 F_{ij}-F_{ik}=-\sum_{t=j+1}^{k}\log f_t .
\end{equation}
The terms after $k$ cancel. A query that needs the older key thus inherits every intervening forget decision, even after both keys have become remote. Gates close to one can make the gap small. Neither rule places a fixed upper bound on the cumulative cost.

\paragraph{A vanishing preference.}
For the logarithmic KERPLE family \citep{kerple}, write $F(x)=\gamma\log(1+\beta x/\gamma)$ with $\beta,\gamma>0$. The gap is
\begin{equation}
 H_F(x,d')=\gamma\log\!\left(1+
          \frac{\beta d'}{\gamma+\beta x}\right).
\end{equation}
It tends to zero despite the unbounded cost of competing with a near key. A final bucket \citep{t5} or a fixed saturating function can bound the absolute cost. Both assign the same limiting penalty to all old keys. More generally, every function with a finite limit has a vanishing gap at fixed separation. A key-specific additive offset can restore distinctions but also changes local logits.

\paragraph{Conditioning on content.}
FIRE learns a function of transformed relative positions \citep{fire}. CABLE conditions positional biases on tokens \citep{cable}. CoPE uses a query-dependent count to select position embeddings \citep{cope}. Our design separates the contribution of every intervening token to a reusable coordinate from the contribution of the two endpoints to a bounded cost. The coordinate requires one causal scan shared across layers. Each layer can still set its own price for the resulting separation.

\section{Two positional encodings}
\label{sec:method}

\subsection{Distance learns shared coordinates}

Let $x_t$ be the input token embedding. We form a causal summary $m_0=0$ and $m_t=0.9m_{t-1}+0.1x_t$ for $t\geq 1$. The width vector and midpoint coordinate are
\begin{align}
 w_t &= 2\sigma\!\left(Ax_t+B(x_t-m_{t-1})+c\right), \\
 z_t &= \sum_{s=1}^{t} w_s - \tfrac12 w_t .
\end{align}
Here $\sigma$ is the elementwise sigmoid. Each global head index has one coordinate channel, reused across the global layers. Positive widths give an ordered coordinate. Initializing $A,B,c$ to zero recovers unit steps. For $j<i$, the separation in one channel is
\begin{equation}
 D_{ij}=z_i-z_j=\frac{w_j+w_i}{2}+\sum_{j<t<i}w_t .
 \label{eq:span}
\end{equation}
Each intervening token contributes its full width. The two endpoints contribute half each. For any $j<k<i$, $D_{ij}=D_{ik}+D_{kj}$, since the two half widths at $k$ sum to one full width. This makes the same span reusable by every query on that axis. Splitting an interior token preserves the distance exactly if its replacements preserve total width and all other widths stay fixed. The learned encoder need not satisfy these conditions under retokenization.

For positive head parameters $\beta$ and $\gamma$, Distance assigns the score
\begin{equation}
 s^{\rm D}_{ij} = u_{ij} -
       \gamma \tanh\!\left(\frac{\beta D_{ij}}{\gamma}\right).
 \label{eq:distance}
\end{equation}
Widths enter only through $D_{ij}$. In particular, a narrow token can bring two other tokens closer while remaining available as a key. There is no separate log-width penalty on its own score.

\paragraph{Geometry in held-out code.}
Figure~\ref{fig:coordinates} traces the coordinate learned by the larger \dq{} model. Across 16,557 headers, the mean width is 1.199 for the keyword \texttt{def} and 0.342 per identifier piece. In the 14,492 names with multiple pieces, the first averages 0.452 and subsequent pieces 0.309. The model thus assigns less distance to the continuation of a name. Within the example, the four steps from \texttt{def} to the second underscore span 2.23 learned units between midpoints. The next four steps to \texttt{args} span 1.17. All three underscores share a vocabulary entry. Their widths differ because the causal summary changes. We test predictive value separately in Section~\ref{sec:coord}.

\begin{figure*}[t]
\centering
\fig{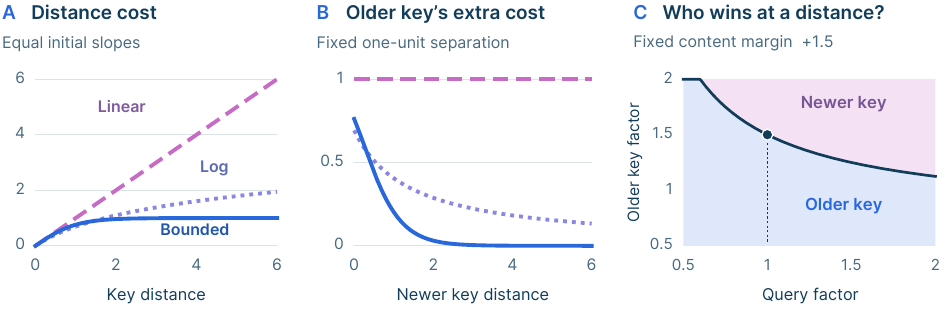}
\caption{How positional rules change competition between keys. \textbf{A} Linear, logarithmic and bounded penalties with the same initial slope. \textbf{B} Extra cost of an older key one unit behind a newer one as both recede. \textbf{C} The curve marks a tie between two distant keys when the older key has a 1.5-nat content advantage. Its ranking changes across this boundary. The dot marks the example in Section~\ref{sec:method}. These panels illustrate the scoring functions analytically.}
\label{fig:competition}
\end{figure*}

\subsection{Distance-QK adapts the bound}

Distance uses the same ceiling for all pairs in a head. To let each pair change this ceiling, two learned vectors $a,b\in\mathbb{R}^{d}$ project the same query and key used for content matching,
\begin{align}
 r_i &= 2^{\tanh(a^\top q_i)}, &
 p_j &= 2^{\tanh(b^\top k_j)}. \label{eq:factors}
\end{align}
Set $C_{ij}=\gamma r_i p_j$. The attention logit is
\begin{equation}
 s_{ij}=u_{ij}-
 C_{ij}\tanh\!\left(\frac{\beta D_{ij}}{C_{ij}}\right).
 \label{eq:score}
\end{equation}
We apply a causal softmax to these scores. The factors lie between $1/2$ and $2$, so $\gamma/4\le C_{ij}\le 4\gamma$. Each global head has its own projections and shape parameters. Zero initialization of $a,b$ makes the first forward pass identical to Distance in Eq.~\ref{eq:distance}. Both methods learn their coordinates from the language modeling objective.

The ratio $C_{ij}/\beta$ locates the transition between local and saturated behavior. At this separation the penalty reaches $\tanh(1)\simeq 0.76$ of its cap. A smaller cap both reduces the maximum cost and brings this transition closer. The head can therefore make a particular key competitive earlier without reducing its initial preference for nearby tokens.

\subsection{What changes with distance?}

\begin{proposition}
For a fixed pair of factors, let $x=\beta D\geq 0$ and $F_C(x)=C\tanh(x/C)$. Then
\begin{align}
 0 &\le x-F_C(x) \le \frac{x^3}{3C^2}, \label{eq:local}\\
 0 &\le C-F_C(x) \le 2C e^{-2x/C} . \label{eq:remote}
\end{align}
The derivative with respect to learned distance at $D=0$ is $\beta$ for every pair in the head.
\end{proposition}
\begin{proof}
The derivative of $x-F_C(x)$ is $\tanh^2(x/C)$, bounded above by $(x/C)^2$. Integrating from zero gives Eq.~\ref{eq:local}. The identity $1-\tanh y=2/(e^{2y}+1)$ gives Eq.~\ref{eq:remote}. The slope follows by differentiation.
\end{proof}

The coordinate and ceiling affect complementary distance ranges. Holding other widths, content and factors fixed, an interior width has derivative
\begin{equation}
 \frac{\partial F_C}{\partial w_t}=\beta\sech^2 y,\qquad
 y=\frac{\beta D_{ij}}{C},\quad j<t<i .
\end{equation}
Endpoint widths have half this effect. Sensitivity to an interior width begins at $\beta$ and vanishes as the cost saturates. The complementary derivative is
\begin{equation}
 \frac{\partial F_C}{\partial C}
   =\tanh y-y\sech^2 y .
\end{equation}
This derivative approaches zero locally and one at large $y$. Thus a change in the cap has greater leverage over distant matches.

\paragraph{Remote competition.}
For two keys $j,k$ with attention weights $\alpha_{ij},\alpha_{ik}$, Eq.~\ref{eq:remote} gives
\begin{align}
 \log\frac{\alpha_{ij}}{\alpha_{ik}}
   &=u_{ij}-u_{ik}-\gamma r_i(p_j-p_k)
       +\epsilon, \label{eq:odds}\\
 |\epsilon| &\leq
 \sum_{t\in\{j,k\}}2C_{it}e^{-2\beta D_{it}/C_{it}} .\nonumber
\end{align}
When both penalties saturate, a query factor alone would shift all distant logits equally. It could control their competition with nearby keys but would cancel from their mutual odds. Varying $p_j$ lets the query modulate a preference among distant keys. The separable form restricts this preference to one key ordering per head for the cap term alone. The content term can reverse that ordering.

\paragraph{When can the ranking reverse?}
Let $m=u_{ij}-u_{ik}>0$ and $p_j>p_k$. In the saturated limit the older key wins exactly when
\begin{equation}
 r_i < r^\star=\frac{m}{\gamma(p_j-p_k)} .
\end{equation}
If $1/2<r^\star<2$, two queries with equal content margins can rank these keys differently. At finite distances this conclusion holds whenever the limiting margin exceeds the error bound in Eq.~\ref{eq:odds} in absolute value. Figure~\ref{fig:competition}C sets $m=1.5$, $\gamma=2$, $p_j=1.5$ and $p_k=0.75$, so the crossover is at $r^\star=1$. Panels A and B use unit slopes, scale one and unit key separation. The example establishes a capability of the scoring rule. Whether a trained model exploits it requires a separate empirical test.

For any pair, the difference in positional penalties is at most $4\gamma$. Hence a content advantage greater than $4\gamma$ guarantees higher pairwise weight regardless of distance.

\paragraph{Pairwise and total mass.}
The mask also shapes the distribution of attention across positions \citep{wu}. Consider a global head and $m$ local keys among $n$ visible keys. If the range of content logits is at most $U$, the total weight on those $m$ keys satisfies
\begin{equation}
 \alpha_{\rm local}
 \le \frac{m e^{U+4\gamma}}{m e^{U+4\gamma}+n-m}.
\end{equation}
This follows by bounding each local logit above by the maximum content score and each other logit below by the minimum minus $4\gamma$. For fixed $m,U,\gamma$, the bound vanishes as $n$ grows. A finite cost keeps a distant match competitive but cannot guarantee persistent local attention. Dedicated windowed heads preserve a local channel.

\subsection{Computational cost}

The two projections add $2d$ parameters per global head. We compute the factors once per position and evaluate Eq.~\ref{eq:score} inside tiled attention \citep{flash}. The cap matrix is an outer product. The nonlinear bias need not be low rank, yet no dense positional matrix needs to be stored. For fixed head count the additional positional state is linear in sequence length $n$. Global attention retains $O(n^2d)$ arithmetic per head. Within each layout we keep the same number of cached keys and values across methods.

For example, at 32K the hybrid 123M model computes $6n$ widths and $60n$ endpoint factors, or 2.16 million scalars. A separate count gate for every causal pair in the 30 global heads would require evaluating $30n(n+1)/2$, or 16.11 billion gates. This comparison counts outputs of the conditioning functions. Both approaches can tile the attention computation, and \dq{} still evaluates a nonlinear penalty for each visible pair.
\section{Experimental design}
\label{sec:eval}

\subsection{Hybrid and full attention layouts}

We train 12-layer decoders with 64-dimensional heads. In the \textbf{hybrid} layout, only a subset of heads can directly access the entire causal prefix \citep{longformer}. Table~\ref{tab:main} groups the 123M Python results by layout so that each comparison holds the attention windows fixed.

\begin{table*}[t]
\centering
\small
\setlength{\tabcolsep}{3pt}
\renewcommand{\arraystretch}{1.12}
\begin{tabular*}{\textwidth}{@{\extracolsep{\fill}}lrrrrrrr@{}}
\toprule
& \multicolumn{3}{c}{Perplexity $\downarrow$} & \multicolumn{3}{c}{\dq{} advantage at 16K} & \multicolumn{1}{r@{}}{32K}\\
\cmidrule(lr){2-4}\cmidrule(lr){5-7}\cmidrule(l){8-8}
Global rule & 4K & 16K & 32K & PPL drop & Adj.\ 95\% CI (\%) & Wins & PPL drop\\
\midrule
\multicolumn{8}{@{}l}{\textbf{Hybrid}\quad 30 global heads, 84 rotary heads with 4K windows and 30 with 128-token windows}\\
\addlinespace[2pt]
RoPE & 3.4991 & 3.2748 & 3.2609 & 4.82\% & $[3.87, 5.90]$ & 208 & 7.26\%\\
NoPE & 3.4898 & 3.2526 & 3.1858 & 4.17\% & $[3.33, 5.10]$ & 204 & 5.07\%\\
ALiBi & 3.4627 & 3.2423 & 4.2525 & 3.87\% & $[3.17, 4.59]$ & 200 & 28.88\%\\
FoX & 3.5143 & 3.3159 & 3.2511 & 6.00\% & $[4.86, 7.31]$ & 218 & 6.97\%\\
CoPE & 3.5152 & 3.3772 & 3.3392 & 7.71\% & $[6.03, 9.71]$ & 213 & 9.43\%\\
PaTH & 3.4424 & 3.1603 & 3.0661 & 1.38\% & $[0.85, 1.92]$ & 173 & 1.36\%\\
log-KERPLE & 3.4123 & 3.1416 & 3.2784 & 0.79\% & $[0.35, 1.22]$ & 154 & 7.75\%\\
CappedDecay & 3.4175 & 3.1398 & 3.1731 & 0.73\% & $[0.27, 1.16]$ & 147 & 4.69\%\\
Distance & \textbf{3.4121} & 3.1251 & 3.0969 & 0.26\% & $[-0.15, 0.67]$ & 133 & 2.34\%\\
\dq{} & 3.4130 & \textbf{3.1168} & \textbf{3.0243} & --- & --- & --- & ---\\
\midrule
\multicolumn{8}{@{}l}{\textbf{Full}\quad 144 global heads across all 12 layers}\\
\addlinespace[2pt]
RoPE & 3.5088 & 3.2096 & 3.1564 & 2.65\% & $[2.04, 3.28]$ & 192 & 3.58\%\\
NoPE & 3.6595 & 3.4218 & 309.7442\rlap{$^{\ast}$} & 8.69\% & $[7.47, 10.01]$ & 224 & 99.02\%\\
Distance & 3.4394 & 3.1460 & 3.1464 & 0.68\% & $[0.28, 1.09]$ & 146 & 3.27\%\\
\dq{} & \textbf{3.4225} & \textbf{3.1245} & \textbf{3.0435} & --- & --- & --- & ---\\
\bottomrule
\end{tabular*}
\par\vspace{3pt}
\begin{minipage}{\textwidth}
\footnotesize
$^{\ast}$ We reproduced the 32K loss increase for Full NoPE with PyTorch SDPA on 16 files and an independent FP32 implementation on three others. Neither check revealed an error in the inference code (Appendix~\ref{app:nope}).
\end{minipage}
\caption{\textbf{Python at 123M parameters and 2.668B training targets per model.} All models score the same final 1,024 targets in each of 235 files. Bold marks the lowest PPL at each length within each layout. The last four columns compare \dq{} with each model in its own layout. Wins count clusters with lower 16K loss for \dq{} out of 233. See Appendix~\ref{app:protocols} for interval adjustment.}
\label{tab:main}
\end{table*}

In hybrid models the first half of the heads in layers 2, 4, 6, 8 and 10 use 128-token rotary windows. The second half in layers 4, 7, 10, 11 and 12 attend globally. Every remaining head uses a 4,096-token rotary window. The 123M decoders have 30 global and 114 windowed heads. The 200M decoders have 40 global and 152 windowed heads.

We name each hybrid model after its global rule. \textbf{Hybrid RoPE} uses a rotary base of 10,000 during 4K training and 500,000 during 16K continuation, following the adjusted base frequency approach \citep{abf}. \textbf{NoPE} uses unrotated dot products with no explicit positional bias. \textbf{Distance} uses learned coordinates and a single cap per head. \textbf{\dq{}} uses Eq.~\ref{eq:score}. All windowed heads retain base 10,000. Throughout, unqualified RoPE and NoPE scores refer to these hybrid models.

In the \textbf{full} layout all 144 heads in the 123M Python decoder see the entire causal prefix. We compare Full RoPE, Full NoPE, Full Distance and Full \dq{}. Each applies its positional rule in every layer. Full RoPE uses the same base schedule as the global heads in Hybrid RoPE. The full distance models share twelve coordinate channels across layers.

For the 123M hybrid layout we also evaluate ALiBi, FoX, CoPE, PaTH and log-KERPLE on Python, and CappedDecay on both corpora. \textbf{log-KERPLE} uses the logarithmic function in Section~\ref{sec:prior}. \textbf{CappedDecay} applies $\gamma\tanh(\beta(i-j)/\gamma)$ to physical distance. Both physical penalties use the same two initial head parameters as Distance, giving log-KERPLE, CappedDecay, Distance and \dq{} a common initial slope. The comparison from CappedDecay to Distance isolates learning the coordinate. The step from Distance to \dq{} tests the additional value of adapting the cap.

\subsection{Training and evaluation}

We use CodeParrot-clean for Python \citep{codeparrot} and FineWeb-Edu for English \citep{fineweb}. Within each corpus and size, models share the backbone initialization, ordered training stream, token budget and optimizer schedule. They train on next-token prediction from scratch with seed 2102. The 123M and 200M models see 2.668B and 4.335B targets, respectively. Training begins at 4K and continues at 16K with 25\% short-context replay. We use the final 16K checkpoint and its positional settings at every evaluation length. No parameters change at 32K. Appendix~\ref{app:train} provides details.

\paragraph{Matched long documents.}
For each example we take nested inputs of 4,096, 16,384 and 32,768 tokens and score the same last 1,024 next-token targets. Our main retrospective comparison uses 235 Python files grouped into 233 project clusters, held constant across model sizes, and 320 English documents from distinct registered domains. We restrict all three lengths to examples supporting 32K. This avoids a change in document composition when measuring extrapolation.

\paragraph{Short files and additional tests.}
We evaluate untruncated Python files of 1,073--3,984 tokens, one from each of 45 project families. A separate pilot evaluates natural long files from 16 families, with all four systems scored in the same environment. We also report a second Python repository sample and a multi-file test (Appendix~\ref{app:additional}). We keep these samples separate throughout.

\begin{figure*}[t]
\centering
\fig{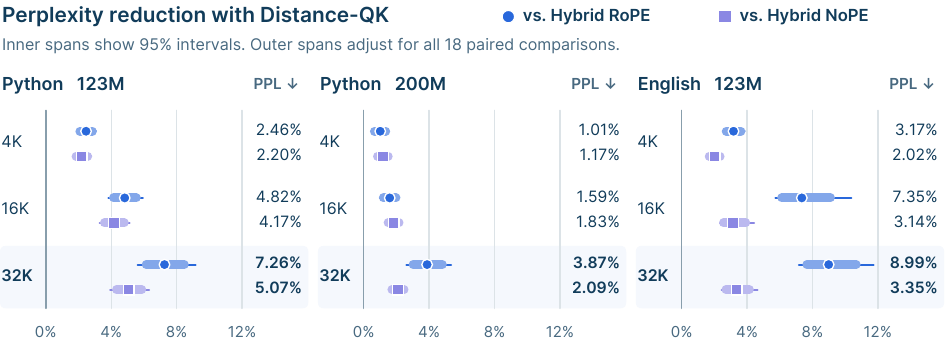}
\caption{\textbf{Lower perplexity in all 18 paired comparisons.} Results use the hybrid targets in Tables~\ref{tab:main} and~\ref{tab:transferpanels}. Circles compare \dq{} with Hybrid RoPE and squares with Hybrid NoPE. Each comparison fixes the window layout. Thick lines show 95\% percentile intervals. Thin lines extend to Bonferroni-adjusted intervals for all 18 comparisons. Percentages transform the paired NLL differences and interval endpoints.}
\label{fig:gains}
\end{figure*}

\paragraph{Estimation.}
We average negative log-likelihood (NLL) per target within each file, then within each project cluster, family or domain, then equally across these units. We report $\mathrm{PPL}=\exp L$ for the resulting mean $L$. For baseline $b$ at context length $n$, define
\begin{equation}
 \delta_b(n)=L_b(n)-L_{\mathrm{QK}}(n).
\end{equation}
Positive differences favor \dq{}. The relative reduction in PPL is $1-\exp(-\delta_b)$. We resample paired evaluation units 20,000 times. Figure~\ref{fig:gains} adjusts for the 18 comparisons of the two baselines at three lengths in three settings. Other intervals are pointwise 95\% unless stated. All intervals condition on the trained weights.

\section{Results}

\begin{table*}[t]
\centering
\small
\setlength{\tabcolsep}{2.4pt}
\begin{tabular*}{\textwidth}{@{\extracolsep{\fill}}llrrrrrr@{}}
\toprule
& & \multicolumn{4}{c}{Hybrid decoders, perplexity $\downarrow$} & \multicolumn{2}{c}{\dq{} gain $\uparrow$}\\
\cmidrule(lr){3-6}\cmidrule(l){7-8}
Corpus and size & Input & Hybrid RoPE & Hybrid NoPE & Distance & \dq{} & vs.\ RoPE & vs.\ NoPE\\
\midrule
Python 200M & 4K & 3.2966 & 3.3020 & 3.2682 & \textbf{3.2634} & 1.01\% & 1.17\%\\
             & 16K & 3.0421 & 3.0494 & 3.0026 & \textbf{2.9938} & 1.59\% & 1.83\%\\
             & 32K & 3.0271 & 2.9720 & 2.9731 & \textbf{2.9099} & 3.87\% & 2.09\%\\
\addlinespace[3pt]
English 123M & 4K & 23.4419 & 23.1659 & \textbf{22.6893} & 22.6989 & 3.17\% & 2.02\%\\
             & 16K & 23.0331 & 22.0331 & 21.3843 & \textbf{21.3407} & 7.35\% & 3.14\%\\
             & 32K & 23.0520 & 21.7080 & 21.7962 & \textbf{20.9797} & 8.99\% & 3.35\%\\
\bottomrule
\end{tabular*}
\caption{\textbf{Transfer across model size and corpus.} The hybrid 200M Python models use 40 global heads and 152 windowed RoPE heads. The 123M English models use the hybrid layout in Table~\ref{tab:main}. We pair the same targets across lengths in 233 Python clusters and 320 English domains. Bold marks the lowest PPL per row.}
\label{tab:transferpanels}
\end{table*}

\subsection{Improvements within the hybrid layout}

Distance and \dq{} both improve over matched RoPE and NoPE in all three settings at 4K and 16K (Tables~\ref{tab:main} and~\ref{tab:transferpanels}). At 32K, Distance retains its lead over RoPE in every setting. Its comparison with NoPE depends on the corpus and model size. \dq{} leads both baselines at every length. All 18 adjusted intervals for $\delta_b$ lie above zero (Figure~\ref{fig:gains}). The smallest difference is 0.01014 nats per token for 200M Python at 4K against RoPE. The largest is 0.09420 for English at 32K against RoPE.

On 200M Python, RoPE narrowly beats NoPE at 4K and 16K, but NoPE leads by 0.055 PPL at 32K. \dq{} improves on the stronger baseline at each length. Its advantage is smaller at 200M than at 123M. Training budgets and corpus coverage also vary with size.

\begin{table}[t]
\centering
\small
\begin{tabular*}{\linewidth}{@{\extracolsep{\fill}}lrr@{}}
\toprule
Method & Python 123M & Python 200M\\
\midrule
RoPE & 3.3795 & 3.1676\\
NoPE & 3.3871 & 3.1690\\
Distance & 3.3329 & 3.1426\\
\dq{} & \textbf{3.3107} & \textbf{3.1393}\\
\bottomrule
\end{tabular*}
\caption{Hybrid decoders on 45 naturally short Python files. Each file fits in one 4K window. We score only real targets, using the checkpoints from Tables~\ref{tab:main} and~\ref{tab:transferpanels}.}
\label{tab:short}
\end{table}

\paragraph{Breadth of the gains.}
We count units on which \dq{} beats both baselines simultaneously. At 4K it wins on 173 of 233 Python clusters at 123M, 133 of 233 at 200M and 211 of 320 English domains. At 32K the counts rise to 198, 157 and 244, respectively. The mean gains therefore extend to a majority of individual units in each setting.

\subsection{Naturally short files}

A 4K suffix of a long file can begin inside a function, whereas a complete short file exposes its imports and opening definitions. Distance improves over both baselines on complete short files at both model sizes (Table~\ref{tab:short}). \dq{} reduces PPL by 2.04\% versus RoPE and 2.26\% versus NoPE at 123M. The corresponding NLL gains are 0.02059 $[0.01340,0.02795]$ and 0.02282 $[0.01598,0.02993]$.

At 200M the PPL reductions are 0.89\% and 0.94\%. The NLL gain over RoPE is 0.00897 $[0.00111,0.01609]$. Against NoPE it is 0.00944 $[-0.00006,0.01787]$. This last comparison remains uncertain.

\subsection{Do the gains persist with full attention?}

\label{sec:full}
Full \dq{} lowers PPL by 2.46\%, 2.65\% and 3.58\% over Full RoPE at 4K, 16K and 32K, and by 0.49\%, 0.68\% and 3.27\% over Full Distance (Table~\ref{tab:main}). Doubling context beyond 16K helps \dq{} ($-2.59\%$) but leaves Distance near 3.146 PPL.

At 32K, Full RoPE improves on Hybrid RoPE by 3.20\%. Full \dq{} scores 0.63\% higher PPL than its hybrid counterpart. Moving to full attention also changes which layers use each rule and the number of coordinate channels. These comparisons cannot isolate the effect of window size alone.

\subsection{How much of the advantage comes from additional context?}

To separate the 4K advantage from the gain on longer inputs, we measure how the loss gap changes with context length,
\begin{align}
 H_b &= \delta_b(32\mathrm{K})-\delta_b(4\mathrm{K}) \nonumber\\
 &= [L_{\mathrm{QK}}(4\mathrm{K})-L_{\mathrm{QK}}(32\mathrm{K})]\nonumber\\
 &\quad -[L_b(4\mathrm{K})-L_b(32\mathrm{K})] .
\end{align}
Across the hybrid models on 123M Python, 200M Python and English, $H_b$ is 0.05042, 0.02937 and 0.06198 nats against RoPE. Against NoPE it is 0.02974, 0.00936 and 0.01375. All six paired pointwise intervals lie above zero. Thus the final advantage includes a larger improvement from extending the input over the full 4K--32K range.

The narrower extrapolation interval reveals a distinction. Extending the English input from 16K to 32K lowers loss by 0.01706 for \dq{} and 0.01487 for NoPE. The difference is 0.00219 $[-0.00027,0.00517]$. Much of the eventual lead over NoPE on English is already present at 16K.
\subsection{Separating the distance rule from the coordinate}
\label{sec:rules}

Within the 123M hybrid layout, log-KERPLE, CappedDecay, Distance and \dq{} begin with the same headwise slopes. At 4K the largest absolute gap between \dq{} and these three alternatives is 0.00132 nats per token. At 16K, \dq{} has the lowest mean loss. Its adjusted interval excludes zero against every hybrid comparator except Distance (Table~\ref{tab:main}). At 32K, \dq{} has lower mean loss than all nine alternatives.

\paragraph{Comparisons with other positional rules.}
At 16K the reduction in PPL is 3.87\% against ALiBi, 6.00\% against FoX and 7.71\% against CoPE. The order changes beyond the training length. ALiBi, the strongest of these three at 16K, rises from 3.2423 to 4.2525 PPL at 32K. FoX improves from 3.3159 to 3.2511 and CoPE from 3.3772 to 3.3392. The corresponding 32K reductions with \dq{} are 28.88\%, 6.97\% and 9.43\%.

\paragraph{Comparison with PaTH.}
PaTH is the closest competitor at 32K. \dq{} lowers PPL relative to PaTH by 0.85\% at 4K, 1.38\% at 16K and 1.36\% at 32K. The lead is already present at the training length. Extending the input from 16K to 32K reduces NLL by 0.03012 nats for \dq{} and 0.03027 for PaTH. The paired difference in these gains is $-0.00015$ $[-0.00221,0.00215]$.

\paragraph{Capping physical distance.}
At 16K, the logarithmic and capped physical penalties differ by less than 0.002 PPL. Extending the same examples to 32K raises log-KERPLE loss by 0.04262 nats and CappedDecay loss by 0.01055. Bounding the physical distance cost reduces this deterioration. Neither physical rule improves on its own 16K score.

\begin{figure*}[t]
\centering
\fig{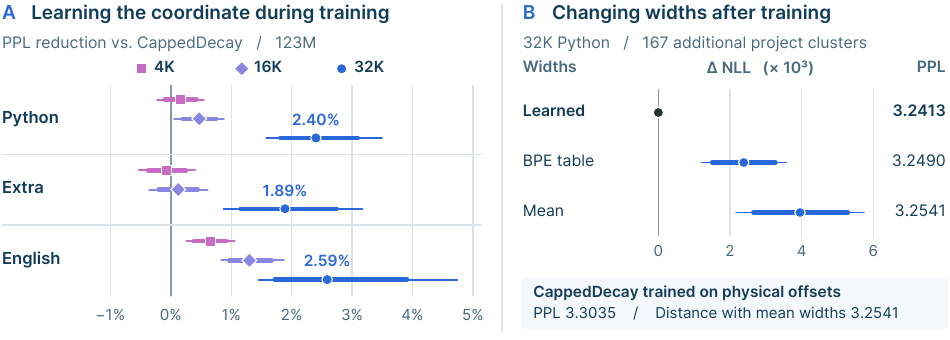}
\caption{\textbf{The contribution of learned coordinates.} \textbf{A} Distance versus the same bounded penalty on physical offsets. Positive values favor Distance. Extra denotes the additional 167 Python clusters. \textbf{B} Inference interventions in the same 123M Distance checkpoint. Positive values indicate increased loss relative to learned widths. Thick lines show pointwise 95\% intervals. Thin lines apply Bonferroni factors of twelve in A and six in B. The physical-offset comparison in B uses a separately trained model.}
\label{fig:metric}
\end{figure*}

\subsection{What does the learned coordinate contribute?}
\label{sec:coord}

\paragraph{Matched training.}
At 32K the step from CappedDecay to Distance lowers PPL by 2.40\% on Python, 1.89\% on the additional Python sample and 2.59\% on English (Figure~\ref{fig:metric}A). Distance wins on 171 of 233, 113 of 167 and 237 of 320 units, respectively. The effect strengthens beyond the training window. On Python the 16K--32K loss change switches from a deterioration of 0.01055 nats to an improvement of 0.00907. In English the deterioration shrinks from 0.03220 to 0.01908. All three 32K advantages and all three increases in advantage since 16K survive adjustment across twelve comparisons. At 4K, the difference from physical offsets remains uncertain on both Python samples.

\paragraph{Which widths does a trained model need?}
We re-evaluate the 123M Distance checkpoint on the additional Python sample. Replacing each channel by its training mean $\bar w$ gives $D_{ij}=\bar w(i-j)$, equivalent to a physical offset with slope $\beta\bar w$. This raises 32K loss by 0.00395 nats, with adjusted interval $[0.00217,0.00574]$. Yet this model still outperforms CappedDecay by 0.01506 nats $[0.00591,0.02694]$ under the same evaluation code (Figure~\ref{fig:metric}B). The two models now use the same functional form at inference. Their trained weights and effective slopes differ.

A lookup table of training means by token type costs 0.00238 nats. Both simplifications retain much of the advantage over physical offsets. These comparisons leave open how precisely individual widths need to track the local context. Appendix~\ref{app:widths} describes calibration and sampling.

\paragraph{Adapting the ceiling.}
On the primary 123M sets, the next step from Distance to \dq{} lowers 32K PPL from 3.0969 to 3.0243 on Python and from 21.7962 to 20.9797 on English. Section~\ref{sec:mechanism} tests where this additional gain arises.

\begin{figure*}[t]
\centering
\fig{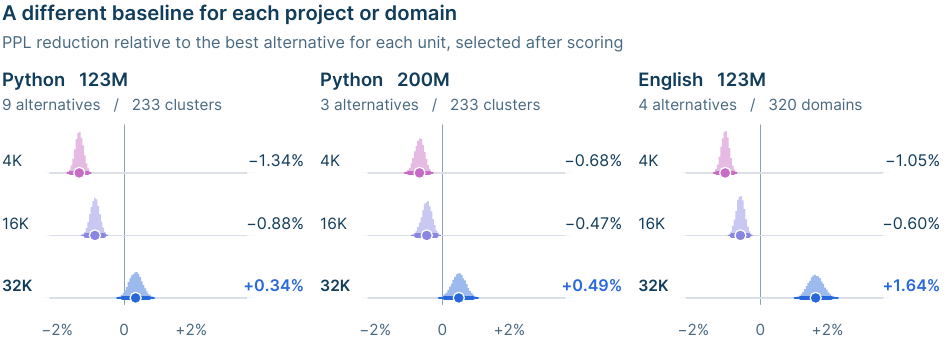}
\caption{\textbf{A stronger comparison at 32K.} For each evaluation unit, an oracle picks the best alternative after seeing its loss. Positive values favor \dq{}. Histograms show 20,000 paired bootstrap estimates. Dots mark observed effects, thick lines give pointwise 95\% intervals and thin lines adjust for nine comparisons. Only English retains a positive lower limit at 32K after adjustment.}
\label{fig:hindsight}
\end{figure*}

\paragraph{Replication across texts.}
On 167 additional Python clusters, the 32K reductions over log-KERPLE, CappedDecay and Distance are 6.48\%, 3.40\% and 1.54\%, respectively. The last interval includes zero in NLL units, $0.01554$ $[-0.00332,0.02981]$. The advantage over the physical cap also transfers to English. CappedDecay gives 22.8383, 21.6660 and 22.3751 PPL at the three lengths. The corresponding reductions with \dq{} are 0.61\%, 1.50\% and 6.24\%.

\subsection{Can a different baseline win on each project?}

To test whether a few large wins drive the aggregate result, we let the comparator vary across projects. An oracle observes the targets and selects the lowest-loss baseline separately for every cluster or domain $u$. The mean gap against this oracle is
\begin{equation}
 M(n)=\frac{1}{N}\sum_{u=1}^N
 \left[\min_{b\in\mathcal{B}} L_{b,u}(n)
              -L_{\mathrm{QK},u}(n)\right].
\end{equation}
Here $\mathcal B$ includes all nine hybrid alternatives in Table~\ref{tab:main} for 123M Python. At 200M it includes RoPE, NoPE and Distance. English additionally includes CappedDecay. The choice can change with context length. Selecting after observing the loss makes this comparator at least as strong as any fixed member of its set.

At 4K and 16K the oracle wins in all three settings. At 32K the sign reverses (Figure~\ref{fig:hindsight}). On 123M Python, \dq{} scores 3.0243 PPL against the oracle's 3.0346. The mean advantage of 0.00339 nats has a 95\% interval of $[-0.00044,0.00737]$. Thus \dq{} beats each fixed alternative on average, while the comparison with per-project selection remains uncertain. \dq{} ranks first on 130 of 233 clusters at both Python model sizes and on 201 of 320 English domains.

\paragraph{Where the ranks change.}
Of the 61 clusters where \dq{} moves into first place at 32K (Figure~\ref{fig:frontier}), its own loss falls on 45. On the other 16, competing methods deteriorate more. Across the 167 additional Python clusters, 52 move into first place and three move out. Here the 32K mean gap against the oracle is less certain, $0.00347$ $[-0.02041,0.02089]$ nats. The rank counts describe the breadth of improvement, whereas the mean reflects its magnitude.

\subsection{Code completion with retrieved context}

\begin{table}[t]
\centering
\small
\setlength{\tabcolsep}{2pt}
\begin{tabular*}{\linewidth}{@{\extracolsep{\fill}}lrrrr@{}}
\toprule
 & \multicolumn{2}{c}{Local} & \multicolumn{2}{c}{Local + BM25}\\
\cmidrule(lr){2-3}\cmidrule(l){4-5}
Method & EM & ES & EM & ES\\
\midrule
RoPE & 1.163 & 36.570 & 2.439 & 40.297\\
NoPE & 1.463 & 36.604 & 3.002 & 40.480\\
log-KERPLE & \textbf{1.614} & 37.020 & 3.790 & 41.290\\
CappedDecay & 1.576 & 36.758 & 3.415 & 40.811\\
Distance & \textbf{1.614} & 36.885 & \textbf{3.940} & \textbf{41.502}\\
\dq{} & \textbf{1.614} & \textbf{37.071} & 3.902 & 41.349\\
\bottomrule
\end{tabular*}
\caption{CrossCodeEval Python line completion for six hybrid 123M models. Exact match (EM) and edit similarity (ES) are percentages on the same 2,665 examples. Higher is better.}
\label{tab:cross}
\end{table}

Does a lower loss translate into better use of supplied evidence? We evaluate the Python split of CrossCodeEval \citep{cross} with matched local suffixes. In the retrieval condition we prepend up to 512 tokens of BM25 context. Both conditions fit within 2,048 tokens including generation. This is a short-context test of evidence use.

With retrieval, \dq{} completes 104 lines exactly, compared with 65 for RoPE and 80 for NoPE (Table~\ref{tab:cross}). The paired improvements are 1.46 percentage points $[0.72,2.22]$ and 0.90 $[0.16,1.63]$ across 471 repositories. Edit similarity improves by 1.05 and 0.87 points. Relative to local prompts, adding retrieved text increases exact match by 2.29 points for \dq{}, 1.28 for RoPE and 1.54 for NoPE (Figure~\ref{fig:transfer}). Distance completes one more retrieved example than \dq{}, a gap of $-0.04$ points for \dq{} $[-0.63,0.55]$. At this length the data support the broader family of distance penalties and leave the incremental generation benefit of conditioning unresolved.
\section{When does the pair-specific cap help?}
\label{sec:mechanism}

\begin{figure*}[t]
\centering
\fig{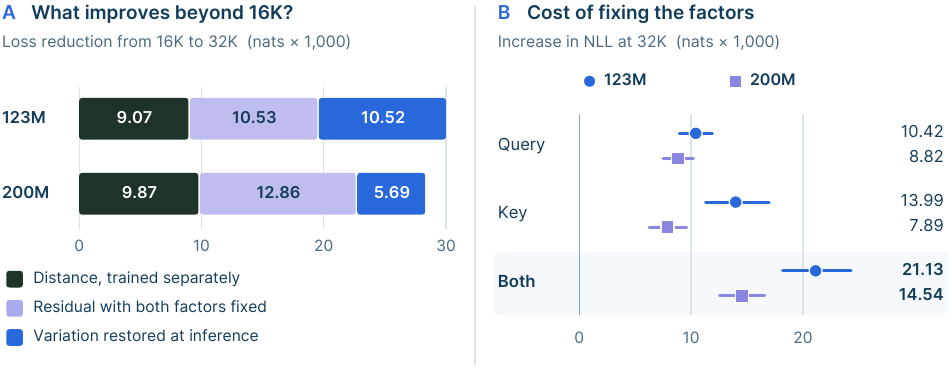}
\caption{\textbf{The learned factors contribute at inference.} \textbf{A} Each bar sums to the 16K--32K gain of \dq{} in Table~\ref{tab:extrap}. Green gives the separately trained Distance model's gain. Lavender adds the difference seen with fixed factors in \dq{}. Blue restores token-dependent factors in that same checkpoint. \textbf{B} Loss from replacing each factor at 32K, with paired 95\% intervals. Both panels use thousandths of a nat per token.}
\label{fig:factors}
\end{figure*}

\subsection{Extrapolation beyond 16K}

Both Distance and \dq{} learn coordinates and a bounded penalty. The latter also learns two projections in Eq.~\ref{eq:factors}. We compare the independently trained models on identical targets.

At 4K, the absolute NLL difference between Distance and \dq{} is at most 0.00148 across the three hybrid settings in Tables~\ref{tab:main} and~\ref{tab:transferpanels}. At 16K it is at most 0.00296. All six pointwise intervals include zero. The hybrid models separate at 32K, where \dq{} lowers PPL by 2.34\% on 123M Python, 2.13\% on 200M Python and 3.75\% on English relative to Distance.

Table~\ref{tab:extrap} shows how each model responds to the extra 16K tokens. The English comparison is especially informative. At 16K the models differ by only 0.00204 nats. At 32K the loss of Distance rises by 0.01908 while that of \dq{} falls by 0.01706. The difference in the response to added context is 0.03614 $[0.03126,0.04132]$. The corresponding differences are 0.02106 $[0.01689,0.02556]$ and 0.01855 $[0.01458,0.02279]$ for 123M and 200M Python. Conditioning the cap consistently improves the transition beyond the training length.

\begin{table}[t]
\centering
\small
\setlength{\tabcolsep}{3pt}
\begin{tabular*}{\linewidth}{@{\extracolsep{\fill}}lrrr@{}}
\toprule
 & \multicolumn{2}{c}{Python} & English\\
\cmidrule(lr){2-3}\cmidrule(l){4-4}
Method & 123M & 200M & 123M\\
\midrule
RoPE & 0.00424 & 0.00493 & $-0.00082$\\
NoPE & 0.02077 & 0.02572 & 0.01487\\
Distance & 0.00907 & 0.00987 & $-0.01908$\\
\dq{} & \textbf{0.03012} & \textbf{0.02843} & \textbf{0.01706}\\
\bottomrule
\end{tabular*}
\caption{Hybrid models. Reduction in NLL from 16K to 32K on fixed targets. Positive values indicate that doubling the available context beyond the training length improves prediction.}
\label{tab:extrap}
\end{table}

\begin{table}[t]
\centering
\small
\setlength{\tabcolsep}{1.5pt}
\begin{tabular*}{\linewidth}{@{\extracolsep{\fill}}lrrrr@{}}
\toprule
 & \multicolumn{2}{c}{123M} & \multicolumn{2}{c}{200M}\\
\cmidrule(lr){2-3}\cmidrule(l){4-5}
Fixed & 16K & 32K & 16K & 32K\\
\midrule
Query & 0.00470 & 0.01042 & 0.00373 & 0.00882\\
Key & 0.00696 & 0.01399 & 0.00521 & 0.00789\\
Both & 0.01061 & 0.02113 & 0.00885 & 0.01454\\
\bottomrule
\end{tabular*}
\caption{NLL increase after replacing factors by their per-head geometric means at inference. All twelve pointwise intervals exclude zero. Both sizes use the same 233 Python clusters.}
\label{tab:freeze}
\end{table}

\begin{figure*}[t]
\centering
\fig{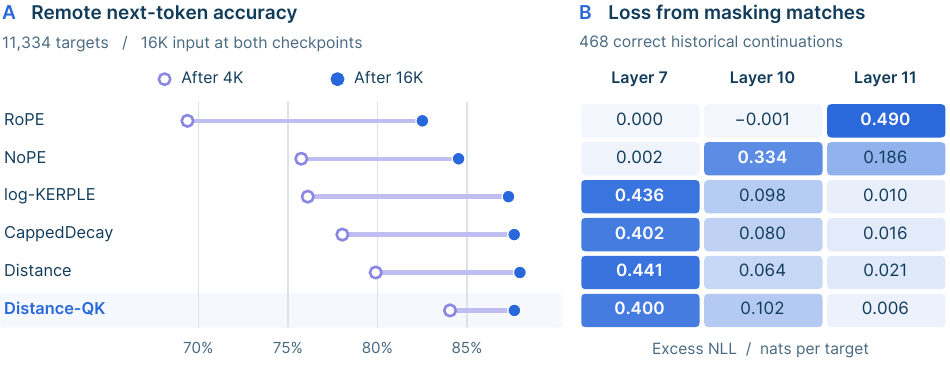}
\caption{\textbf{A} Hybrid next-token accuracy on 11,334 targets with a repeated eight-token prefix at least one window away. We evaluate both checkpoints on the same 16K inputs. \textbf{B} On a separate development sample with correct historical continuations, we mask the matching keys or nearby control keys in one layer at a time. Values give the excess NLL of masking matches. Bold marks the largest effect among the three tested layers for each rule.}
\label{fig:reuse}
\end{figure*}

\subsection{Removing variation at inference}

A training comparison allows the rest of the network to adapt. To test whether a trained model still uses the two factors, we estimate their per-head geometric means on 1,048,576 training inputs. We then replace $r_i$, $p_j$, or both with these constants at every global layer of both frozen Python models. The content projections and dot-product rule remain intact. Later hidden states can change in response to earlier interventions.

Each replacement raises NLL (Table~\ref{tab:freeze}). At 123M, fixing both costs 0.02113 nats at 32K. At 200M, it costs 0.01454 $[0.01255,0.01657]$ nats at 32K. At both sizes, replacing the query factor alone costs more than twice as much at 32K as at 16K. At 200M, the sum of the two individual costs exceeds the joint cost by 0.00217 $[0.00164,0.00271]$ at 32K. This overlap is consistent with Eq.~\ref{eq:odds}, where the query controls the magnitude of the key-dependent offset. The experiment does not assign independent semantic roles to the two projections.

\paragraph{Accounting for the extrapolation gain.}
Define $G=L(16\mathrm{K})-L(32\mathrm{K})$. Write $G_D$ for Distance, $G_F$ for \dq{} with both factors fixed at inference, and $G_Q$ for intact \dq{}. Figure~\ref{fig:factors}A decomposes the difference
\begin{equation}
 G_Q-G_D=(G_F-G_D)+(G_Q-G_F).
\end{equation}
Restoring token-dependent factors accounts for 0.01052 of the 0.02106 additional nats at 123M and 0.00569 of 0.01855 at 200M. This term is positive on 186 and 180 of 233 clusters, respectively. Both terms at both sizes remain positive after adjustment for four contrasts. The second term changes only inference within one model. The first compares two different trained networks and includes any other adaptations in their weights.

\subsection{Does the distant text matter?}

On 16 natural Python files, we replace distant history with text from another project, preserving the first 16 tokens and the most recent 16K. At 200M this raises \dq{} loss by 0.02163 nats, exceeding the cost for RoPE by 0.01221 $[0.00476,0.02005]$. Against Distance, the difference is $-0.00259$ $[-0.00930,0.00375]$. Relative to Distance, the clearest change is a smaller cost of adding unrelated text. This effect depends on document structure (Appendix~\ref{app:additional}).

\subsection{When and where is remote evidence used?}
\label{sec:reuse}

\paragraph{Before long-context training.}
We evaluate both hybrid training endpoints at 16K on the same 235 files. For the 4K checkpoint, the loss reduction from extending the input to 16K is 0.04698 nats for \dq{} and 0.00682 for Distance. After 16K training the reductions are 0.09078 and 0.08788. The gap in gains shrinks by 0.03726 nats $[0.03044,0.04476]$ across these two checkpoints. At 32K the gap in extrapolation reappears (Table~\ref{tab:extrap}). Both methods retain their scoring rule across stages. The global RoPE base changes between stages, so its trajectory also includes a change in frequencies.

\paragraph{Remote reuse.}
For each target, we locate the latest earlier occurrence of the preceding eight tokens within the 16K input. We retain it if the following token is at least 4,096 positions behind the predicting query, regardless of whether it matches the target. This yields 11,334 positions in 199 files. The most recent continuation agrees with the target in 9,139 cases (80.63\%). Before 16K training, \dq{} predicts 84.05\% correctly, ahead of Distance at 79.90\% and RoPE at 69.39\% (Figure~\ref{fig:reuse}A). The paired accuracy advantage over Distance falls from 4.15 points $[2.84,5.35]$ to $-0.31$ $[-0.71,0.09]$ after continuation. The two endpoints show an early advantage in transfer. They cannot identify the update at which retrieval emerged.

\paragraph{Layer interventions.}
In a separate 16-project development sample, we use the hybrid models and block attention from selected queries to all previous continuations of their matching prefixes. We compare this intervention with blocking the same number of nearby nonmatching keys outside the window. We intervene on all six global heads in one layer and propagate the changes through the rest of the network. This controls for the count and approximate location of deleted keys. Their attention masses can differ.

On 468 targets for which the latest continuation is correct, the largest excess loss among the three layers occurs at layer 7 for all four distance rules, layer 10 for NoPE and layer 11 for RoPE (Figure~\ref{fig:reuse}B). The shared layer-7 pattern extends to methods with no query or key factor. The peak layer for every method persists in all 78 ways to leave out two contributing projects. The four distance rules also share their scale initialization.

On 93 targets where \emph{every} earlier continuation is wrong, the same intervention in \dq{} changes loss by $-0.074$, $-0.071$ and $-0.013$ nats at layers 7, 10 and 11. Removing the matches now helps. The network can reuse a distant continuation without reliably identifying when that continuation is obsolete. This small, concentrated sample motivates a distinction between retrieving relevant history and deciding whether it still applies.

\begin{table*}[t]
\centering
\small
\setlength{\tabcolsep}{2.5pt}
\renewcommand{\arraystretch}{1.10}
\begin{tabular*}{\textwidth}{@{\extracolsep{\fill}}lrrrrrrr@{}}
\toprule
& \multicolumn{2}{c}{Correct predictions} & \multicolumn{2}{c}{Top-1 (\%) $\uparrow$} & \multicolumn{2}{c}{NLL $\downarrow$} & \multicolumn{1}{r@{}}{Top-1 change}\\
\cmidrule(lr){2-3}\cmidrule(lr){4-5}\cmidrule(lr){6-7}\cmidrule(l){8-8}
Global rule & 16K & 32K & 16K & 32K & 16K & 32K & 32K minus 16K (pp)\\
\midrule
\multicolumn{8}{@{}l}{\textbf{Full}\quad 144 global heads}\\
RoPE & 9,892 & 9,817 & 87.28 & 86.62 & 0.5385 & 0.5527 & $-0.66\ [-1.06,-0.29]$\\
NoPE & 9,742 & 1,851 & 85.95 & 16.33 & 0.5841 & 5.7266 & $-69.62\ [-73.49,-64.77]$\\
Distance & \textbf{9,957} & 9,565 & \textbf{87.85} & 84.39 & 0.5207 & 0.6632 & $-3.46\ [-5.13,-1.99]$\\
\dq{} & 9,954 & \textbf{9,919} & 87.82 & \textbf{87.52} & \textbf{0.5094} & \textbf{0.5100} & $-0.31\ [-0.61,+0.01]$\\
\midrule
\multicolumn{8}{@{}l}{\textbf{Hybrid}\quad 30 global heads and 114 windowed RoPE heads}\\
Distance & \textbf{9,968} & 9,733 & \textbf{87.95} & 85.87 & 0.5192 & 0.5977 & $-2.07\ [-2.94,-1.26]$\\
\dq{} & 9,933 & \textbf{9,946} & 87.64 & \textbf{87.75} & \textbf{0.5145} & \textbf{0.5110} & $+0.11\ [-0.28,+0.55]$\\
\bottomrule
\end{tabular*}
\caption{\textbf{Predicting continuations of distant prefixes.} Final 123M Python checkpoints score the same 11,334 targets in 199 files. Each preceding eight-token sequence already has a distant match at 16K. We pool targets across the 198 contributing clusters. The last column reports percentage-point changes with pointwise 95\% intervals from paired resampling of all 233 clusters.}
\label{tab:remote}
\end{table*}

\paragraph{Retaining matches as context grows.}
We now hold the final checkpoint fixed and double the input to 32K (Table~\ref{tab:remote}). Full Distance and Full \dq{} differ by only three correct predictions at 16K. With another 16K tokens visible, Distance loses 392 correct predictions on net and \dq{} loses 35. At 32K, Full \dq{} leads Full Distance by 3.12 percentage points $[1.82,4.68]$ and Full RoPE by 0.90 $[0.32,1.48]$. The corresponding lead over Distance in the hybrid layout is 1.88 points $[1.11,2.73]$. Full Distance incurs an extra 0.1425 nats per target in this subset, compared with 0.0006 for Full \dq{}. The small change for \dq{} is consistent with retaining useful matches despite the additional history. At large learned distances, Distance assigns nearly the same penalty to all keys in a head. The pair-specific cap can still distinguish those keys. The matched predictions support this interpretation, although the two networks also differ in their learned representations.

\newpage
\paragraph{Contribution to overall loss.}
These 11,334 targets make up 4.71\% of all scored positions and account for 21.8\% of the 32K loss gap between Full Distance and Full \dq{}. We sum losses on the subset, divide by all 1,024 targets in each file and average over clusters. For Full \dq{} alone, extending context raises the contribution of these positions by 0.00006 nats per token. The remaining positions contribute a reduction of 0.02635 nats, accounting for the entire net gain.

\paragraph{Newly visible matches.}
We separately count targets whose preceding eight tokens first acquire an exact match when we extend the input to 32K. There are 6,432 such targets. In an exploratory split, the 53 clusters averaging at least 32 per 1,024 account for 86.4\% of the net loss reduction of Full \dq{}. In these 53 clusters the mean NLL falls by 0.0999 nats for Full \dq{} and 0.0711 for Full RoPE. In the 58 clusters with no new matches, Full \dq{} loss rises by 0.0123 nats. The grouping measures a project-level association. It cannot establish which tokens the model copied.

\newpage
\section{Conclusion}

Distance learns how much of the separation between a query and a key each token contributes. \dq{} also learns how much that separation should cost each pair. Both improve over matched RoPE and NoPE at 4K and 16K. At 32K, learning the coordinate reduces perplexity by 1.89--2.59\% over physical offsets in three 123M samples. Making the ceiling specific to the pair reduces it further in all three main settings and gives the lowest 32K loss among the tested methods. With all 144 heads global on 123M Python, \dq{} lowers 32K perplexity by 3.58\% relative to RoPE. On targets with distant prefix matches already visible at 16K, \dq{} retains nearly all its accuracy when context doubles. Distance loses 3.46 percentage points on the same targets.

\section*{Limitations}

We use one training seed and tokenizer at two model sizes with equal depth. The extreme Full NoPE result describes one trained checkpoint. We test fully global decoders only on 123M Python. The other evaluations use the hybrid layout. Intervals reflect sampling variability for fixed models. Our results do not establish robust conflict resolution or gains under equal training time. Appendix~\ref{app:train} quantifies the overhead.
\clearpage
\raggedbottom
\let\originalbib\thebibliography
\renewcommand{\thebibliography}[1]{\originalbib{#1}\setlength{\itemsep}{3pt}}
\bibliography{references}
\clearpage
\appendix
\section{Implementation and training}
\label{app:train}

\begin{table}[h]
\centering
\small
\begin{tabular*}{\linewidth}{@{\extracolsep{\fill}}lrr@{}}
\toprule
Property & 123M & 200M\\
\midrule
Model width & 768 & 1,024\\
Feed-forward width & 2,048 & 2,688\\
Heads per layer & 12 & 16\\
Hybrid (128 / 4K / full) & 30 / 84 / 30 & 40 / 112 / 40\\
\midrule
RoPE or NoPE & 122,702,592 & 199,779,328\\
Distance & 122,711,874 & 199,795,800\\
\dq{} & 122,715,714 & 199,800,920\\
\midrule
4K updates & 75,264 & 122,304\\
16K updates & 6,144 & 9,984\\
\bottomrule
\end{tabular*}
\caption{Hybrid head counts, trainable parameters and update budgets. The 123M fully global decoders have 122,702,592 parameters for RoPE or NoPE, 122,721,324 for Distance and 122,739,756 for \dq{}. Tied embeddings count once.}
\label{tab:config}
\end{table}

\paragraph{Decoder.}
All models use pre-layer RMS normalization, bias-free attention projections, gated feed-forward layers and tied token embeddings. The vocabulary is the 49,152-entry \href{https://huggingface.co/HuggingFaceTB/SmolLM2-135M}{SmolLM2-135M tokenizer}. We use no pretrained weights. In hybrid models the shared coordinate projection adds $(2d_{\rm model}+1)H$ parameters for $H=6$ or $8$ global heads in each global layer. Across the five layers, the two factor projections add 3,840 or 5,120 parameters to Distance (Table~\ref{tab:config}).

\paragraph{Initialization.}
Hybrid layers 4, 7, 10, 11 and 12 use the exponent bands $[4,8]$, $[5,9]$, $[6,10]$, $[7,11]$ and $[7,12]$. Full attention uses these same bands at those layers, linearly interpolates their endpoints between them and uses $[4,8]$ in layers 1--3. We space the $H$ exponents $s$ uniformly over each closed interval. Head parameters start at
\begin{align}
 \beta_0&=2^{-s}, &
 \gamma_0&=8-5(s-4)/8 .
\end{align}
We parameterize $\beta$ and $\gamma$ with softplus plus $10^{-6}$ and $0.5$, respectively. Both are trained at the backbone learning rate with zero weight decay. The query and key factor projections follow the ordinary backbone parameter group.

\paragraph{Data streams.}
Python uses repository splits of CodeParrot-clean at revision \texttt{35a59fb025bc}. English uses five shards from the 10BT sample of FineWeb-Edu at revision \texttt{87f09149ef47}. Of 9,216 English continuation windows at 16K, 4,922 are naturally long documents and 4,294 concatenate texts from the same domain. The English test inputs each come from one document. Models trained on the two corpora share no learned weights.

\paragraph{Optimization.}
Each update has 32,768 next-token targets. Two consecutive continuation updates together contain three 16K windows and four replayed 4K windows. Total target counts, including replay, are 2,667,577,344 and 4,334,813,184. We reset AdamW at the stage boundary. The moment coefficients are $(0.9,0.95)$, with $\epsilon=10^{-8}$, gradient clipping at norm 1 and weight decay 0.05 except for the two shape parameters. The 4K and 16K learning rates warm up linearly for 2\% and 8\% of updates to $6\times10^{-4}$ and $1.5\times10^{-4}$. They remain constant until the last 12\% of each stage, then fall linearly to one tenth of peak. The tied embedding uses a multiplier of 0.15 during continuation. All methods use the next-token objective without an auxiliary distance or width penalty.

\paragraph{Efficiency.}
Our distance models use BF16 attention inputs and FP32 positional arithmetic. A parallel prefix computation constructs the shared coordinates once before the decoder layers. The tiled kernel combines row and column factors when scoring each tile. On one RTX PRO 6000, the 200M \dq{} run processed 95,991 and 77,490 targets per second in the two stages, respectively. Corresponding rates were 102,194 and 88,579 for RoPE and 104,596 and 90,778 for NoPE. These training logs span driver versions. They indicate overhead rather than an inference benchmark. Autoregressive use also requires coordinates and key factors alongside cached keys and values.

\section{Evaluation and uncertainty}
\label{app:additional}

\begin{table*}[t]
\centering
\small
\setlength{\tabcolsep}{5pt}
\begin{tabular*}{\textwidth}{@{\extracolsep{\fill}}llrrrrrr@{}}
\toprule
Python sample & Size & Input & RoPE & NoPE & Distance & \dq{} & Units\\
\midrule
Additional repositories & 123M & 4K & 3.5888 & 3.5876 & \textbf{3.5306} & 3.5494 & 167\\
 & & 16K & 3.3948 & 3.3621 & \textbf{3.2394} & 3.2546 & 167\\
 & & 32K & 3.3871 & 3.3224 & 3.2411 & \textbf{3.1911} & 167\\
 & 200M & 4K & 3.3547 & 3.3772 & 3.3434 & \textbf{3.3293} & 167\\
 & & 16K & 3.0988 & 3.1270 & 3.0714 & \textbf{3.0603} & 167\\
 & & 32K & 3.0932 & 3.0774 & 3.0670 & \textbf{3.0033} & 167\\
\midrule
Natural long files & 123M & 4K & 3.3786 & 3.3523 & 3.3115 & \textbf{3.2893} & 16\\
 & & 16K & 3.2671 & 3.2256 & 3.1611 & \textbf{3.1259} & 16\\
 & & 32K & 3.2737 & 3.2044 & 3.1814 & \textbf{3.0936} & 16\\
 & 200M & 4K & 3.0779 & 3.0908 & 3.0919 & \textbf{3.0704} & 16\\
 & & 16K & 2.9504 & 2.9695 & 2.9488 & \textbf{2.9278} & 16\\
 & & 32K & 2.9519 & 2.9546 & 2.9713 & \textbf{2.8975} & 16\\
\midrule
Same-project packing & 123M & 4K & 3.1621 & 3.1831 & \textbf{3.0935} & 3.0936 & 39\\
 & & 16K & 3.0905 & 3.1162 & 3.0119 & \textbf{2.9857} & 39\\
 & & 32K & 3.0891 & 3.0948 & 3.0040 & \textbf{2.9593} & 39\\
 & 200M & 4K & 2.9522 & 2.9403 & 2.9264 & \textbf{2.9164} & 39\\
 & & 16K & 2.8918 & 2.8966 & 2.8654 & \textbf{2.8252} & 39\\
 & & 32K & 2.8986 & 2.8857 & 2.8576 & \textbf{2.7948} & 39\\
\bottomrule
\end{tabular*}
\caption{Additional Python evaluations with matched hybrid layouts. The unit is a repository cluster in the first block and a project family in the others. Both model sizes use the same evaluation units. Each row gives perplexity on the final 1,024 targets.}
\label{tab:extra}
\end{table*}

\paragraph{Repository and domain samples.}
The main Python sample and the additional repositories in Table~\ref{tab:extra} use one suffix per repository, screened for training overlap and near duplicates. We average files in the same duplicate cluster before estimating means and intervals. The additional set excludes clusters linked to the main sample and contains 172 files in 167 clusters. On these additional clusters, the separate 123M Full RoPE model scores 3.6282, 3.3234 and 3.3006 at 4K, 16K and 32K. We pair archived scores by stream signature, evaluation metadata and target hash. English has one document per registered domain. No comparisons pool absolute losses across languages.

\paragraph{Additional Python sources.}
The new tests use public Python package releases. Screening excludes known training and prior evaluation repositories, checks file hashes and rejects suffixes sharing any of 16 aligned 64-token target blocks with the training arrays. This procedure reduces direct overlap but cannot exclude every derivative. We evaluate both model sizes on identical files. For packed inputs, source files share a project and all scored targets come from one file. None of the 45 short files is used in a long input. Thirty-five share a family with another test and ten come from previously unrepresented families. Right padding in the short-file kernel is invisible to scored positions.

\paragraph{Paired inference.}
Within each sample, bootstrap draws preserve the joint vector of model and length scores. Percentile limits use the 0.025 and 0.975 quantiles. For the retrospective 18-comparison family in Figure~\ref{fig:gains}, the outer limits use $0.025/18$ and $1-0.025/18$. This adjustment covers the displayed contrasts conditional on the checkpoints. It does not correct for model development or checkpoint selection. The two Python sizes share evaluation units and are never counted as independent replications.

\paragraph{Natural long files at 32K.}
On 16 project families, \dq{} reduces mean NLL relative to RoPE and NoPE by 0.05659 and 0.03520 nats at 123M and by 0.01862 and 0.01953 at 200M. After adjustment for the two baseline comparisons at each size, the respective lower confidence limits are 0.03802 and 0.01986 at 123M and 0.00698 and 0.00868 at 200M. The prefix substitution analyses below are exploratory.

\paragraph{Prefix substitution.}
For 32K inputs we keep the first 16 tokens and the most recent 16K. We replace the intervening text with an equal-length span from another project family and average the losses from two fixed donors to obtain $L_X$. The net gain satisfies

\begin{equation}
 L_{16}-L_{32}=(L_X-L_{32})-(L_X-L_{16}).
\end{equation}
On natural files the second term is 0.03181 nats for Distance and 0.01121 for \dq{}, a reduction of 0.02061 $[0.01143,0.03035]$. For the 39 packed families, the first term increases by 0.01532 with 200M \dq{} relative to Distance. The second increases by 0.00723. The net difference is 0.00808 $[-0.00087,0.01897]$. Here the larger response to the original text coincides with greater sensitivity to unrelated text. Intervals condition on the two donor assignments.

\begin{figure*}[t]
\centering
\fig{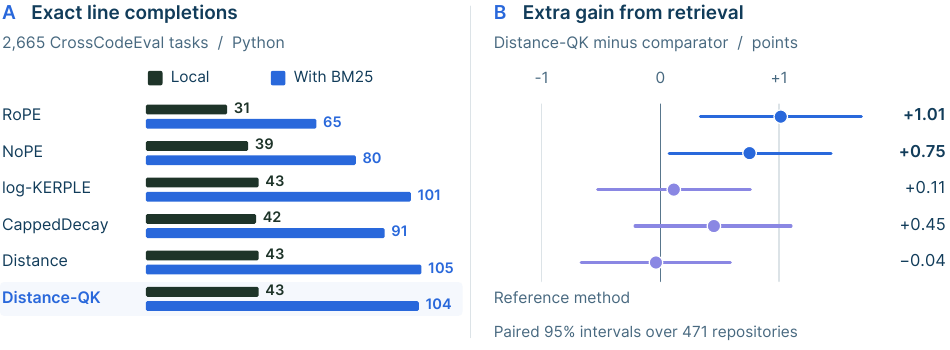}
\caption{\textbf{Use of retrieved context in CrossCodeEval.} \textbf{A} Counts of exact completions out of 2,665 with and without BM25 snippets. \textbf{B} The increase in exact-match percentage for \dq{} minus the corresponding increase for each alternative. Intervals resample the same repositories across both prompts and models. They are pointwise and exploratory.}
\label{fig:transfer}
\end{figure*}

\section{Additional evaluation protocols}
\label{app:protocols}

\paragraph{Multiplicity.}
Table~\ref{tab:main} uses the same 20,000 paired draws of the 233 project clusters for all rows. We compute each PPL reduction from the paired mean NLL difference within a layout. We apply a Bonferroni correction across the twelve 16K contrasts in the table. The resulting intervals use quantiles $0.025/12$ and $1-0.025/12$ before conversion to percentages. For Figure~\ref{fig:hindsight} we select the minimum alternative NLL within each unit, then resample. We correct across nine settings and lengths. Figure~\ref{fig:factors}A uses four contrasts. These families share observations.

\paragraph{Full NoPE diagnostics.}
\label{app:nope}
From 16K to 32K, loss rose in all 233 clusters and suffix top-1 accuracy fell from 74.25\% to 15.94\%. We sampled one file from each of 16 project clusters by hash. At 32K, switching to the PyTorch memory-efficient attention backend changed mean NLL by $+0.00018$ nats, compared with $+4.7880$ from doubling context. On three other files selected for low, median and high loss increases, an independent FP32 forward pass reproduced the increase (2.0006 to 6.1936 nats). For 32 evenly spaced suffix queries in each of these files, the mean attention mass on the most recent 128 keys in layers 7--9 fell from 91.27\% to 0.26\%. This pattern is consistent with the loss of attention concentration reported by \citet{wangnope} beyond the training window. These checks cannot identify a unique cause or assess variation across training runs.

\paragraph{Training endpoints.}
We evaluate the same 16K inputs after each stage. Within each project cluster we subtract 16K from 4K loss, contrast models, then difference these contrasts between stages. Accuracy divides resampled hit counts by the corresponding target counts. Eligibility is fixed across models and stages.

\paragraph{Completion.}
We use the CrossCodeEval Python BM25 release. Both prompts end with the same local suffix. Prompts contain at most 1,998 tokens. We decode greedily for up to 50 tokens, stopping at a newline or end of sequence. The scorer compares trimmed first lines. Edit similarity is one minus character Levenshtein distance divided by the longer length. We average over examples and resample repositories jointly across prompts and methods. An earlier analysis used 512 of these tasks.

\paragraph{Layer masks.}
Among 583 positions, 468 have a correct latest continuation, 93 have no correct continuation and 22 have only earlier correct matches. The 468 targets span 13 projects, two contributing 306. We choose distinct control keys within 128 tokens of each remote match, preferring offsets within 32. We renormalize attention and average per target.

\paragraph{Additional hybrid baselines.}
All four methods use the same 30 global slots and training schedule as hybrid \dq{}. ALiBi slopes are $2^{-s}$ with exponents 2, 4, 6, 8, 1 and 3 in head order. For the input-dependent FoX gate, we initialize the trainable bias to zero and draw the projection weights from $\mathcal{N}(0,0.02^2)$ \citep[Appendices B and D]{fox}. The time-scale initialization in Appendix D of \citet{fox} applies to the fixed and input-independent variants. CoPE reverse-sums sigmoid scores through the current key, caps the count at 64 and interpolates a 65-entry table per layer.

For PaTH \citep{path}, each global head applies a sequence of maps $I-b_t v_t v_t^\top$. A rank-32 projection, a width-three causal depthwise convolution and SiLU produce the directions, which we normalize to unit length per head. A separate affine projection with zero initial bias produces $b_t=2\sigma(a_t)$. We use Flash Linear Attention 0.6.2 without an additional forget gate. The hybrid PaTH model has 122,915,742 parameters.

\section{Measuring token widths}
\label{app:widths}

\paragraph{Coordinate measurements.}
We compute the eight channels of the 200M Python \dq{} checkpoint on the entire causal prefix of each main 32K example. We match a line-initial \texttt{def} token after optional whitespace and \texttt{async}, a space, an ASCII identifier occupying whole tokenizer pieces, then a piece beginning with an opening parenthesis. We inspect at most 32 tokens on either side. This lexical procedure can include examples in strings. It finds 16,557 headers in 159 files from 158 clusters. Figure~\ref{fig:coordinates} weights each match equally. Equal cluster weights give 1.218 for the keyword and 0.354 for the mean name piece. Channel averages serve only to visualize the coordinate. Each head uses its own channel. We selected the header in Figure~\ref{fig:coordinates} for readability. The cluster averages give each project equal weight even when a file contains many matching definitions.

\begin{table}[t]
\centering
\footnotesize
\setlength{\tabcolsep}{1.85pt}
\begin{tabular*}{\linewidth}{@{\extracolsep{\fill}}llrrr@{}}
\toprule
Sample & Input & Gain & Adjusted CI & Wins\\
\midrule
Python & 4K & 1.59 & $[-2.26,5.50]$ & 121/233\\
 & 16K & 4.70 & $[0.54,8.81]$ & 135/233\\
 & 32K & 24.31 & $[15.92,35.56]$ & 171/233\\
 & Change & 19.61 & $[12.51,29.78]$ & 166/233\\
\addlinespace[3pt]
Extra & 4K & $-$0.68 & $[-5.30,4.02]$ & 80/167\\
 & 16K & 1.23 & $[-3.54,6.11]$ & 88/167\\
 & 32K & 19.07 & $[8.78,32.20]$ & 113/167\\
 & Change & 17.84 & $[9.08,29.38]$ & 114/167\\
\addlinespace[3pt]
English & 4K & 6.55 & $[2.58,10.64]$ & 190/320\\
 & 16K & 13.09 & $[8.40,18.90]$ & 209/320\\
 & 32K & 26.21 & $[14.64,48.59]$ & 237/320\\
 & Change & 13.12 & $[3.70,31.16]$ & 208/320\\
\bottomrule
\end{tabular*}
\caption{Distance against CappedDecay, in thousandths of a nat per target. Positive values favor learned coordinates. Change is the increase in gain from 16K to 32K. Wins count positive paired differences. Extra denotes the additional Python clusters.}
\label{tab:coordinate}
\end{table}

\newpage
\paragraph{Paired coordinate comparisons.}
Figure~\ref{fig:metric}A reports CappedDecay minus Distance NLL transformed to relative PPL reduction. We adjust for three lengths and the 16K--32K change in the NLL difference on each of three samples. Table~\ref{tab:coordinate} gives the paired estimates using the archived final predictions.

\paragraph{Frozen coordinates.}
Figure~\ref{fig:metric}B uses local BF16 evaluations of the same 172 files in 167 additional Python clusters. Distance gives 3.24129 PPL locally and 3.24110 in the archive. We pair all interventions with the local predictions. We estimate six channel means and per-token means over 2,097,152 training positions from 32 pairs of continuation updates spaced across training. The lookup table uses channel means for unseen token types. We compare the table and channel means with learned widths in the same checkpoint. We also compare CappedDecay with Distance using learned widths and using channel means. For these four reported contrasts we use the same paired bootstrap as in the main study and retain the original Bonferroni factor of six.
\end{document}